\documentclass[10pt,twocolumn,letterpaper]{article}
\usepackage[pagenumbers]{cvpr}
\usepackage[T1]{fontenc}

\usepackage{longtable,array}
\usepackage{colortbl}

\usepackage{algorithm}
\usepackage{algpseudocode}

\usepackage{needspace}

\definecolor{cvprblue}{rgb}{0.21,0.49,0.74}
\usepackage[pagebackref,breaklinks,colorlinks,allcolors=cvprblue]{hyperref}

\def\confName{CVPR}
\def\confYear{2027}
\title{Angular Low-Frequency Modeling and Action Refinement\\
for General Vision-and-Language Navigation}

\author{
Xiangzhu Kong$^{1}$, Shaokun Wang$^{1}$, Peng Zhang$^{1}$, Yiming Nie$^{2}$, Weili Guan$^{1}$ \\
$^{1}$Harbin Institute of Technology, Shenzhen, China \\
$^{2}$niidt, Beijing, China \\
{\tt\small \{wangshaokun, guanweili\}@hit.edu.cn} \\
}

\begin{document}
\maketitle
\begin{abstract}
Vision-and-language navigation (VLN) requires agents to ground language instructions in visual observations and make sequential navigation decisions in unseen environments.  However, generalization across diverse scenes, instruction styles, and tasks, as well as sim-to-real transfer, remains challenging.  
We therefore  propose FLARE-Nav, a Frequency-Guided Learning and Action REfinement method for General VLN, and evaluate it across these four dimensions. 
First, to improve spatial understanding for generalization, we introduce an \textbf{angular low-frequency spatial representation} of panoramic observations and incorporate it into world-model training via \textbf{frequency-guided spatial representation learning}.
Second, we design \textbf{Spatio-Temporal Action Refinement (STAR)}, which integrates the predicted spatial representation with navigation history to refine navigation decisions through stopping adjustment, candidate assessment, and on-demand resampling. 
Experiments demonstrate that FLARE-Nav achieves the best overall performance across the four generalization dimensions, with a notable 4.18 percentage point improvement in SPL over Memoir on the GSA-R2R N-Basic split. Behavioral analyses further show that it effectively mitigates directional selection and stopping decision errors. 

\end{abstract}
\section{Introduction}

\begin{figure}[t]
\centering
\includegraphics[width=\columnwidth]{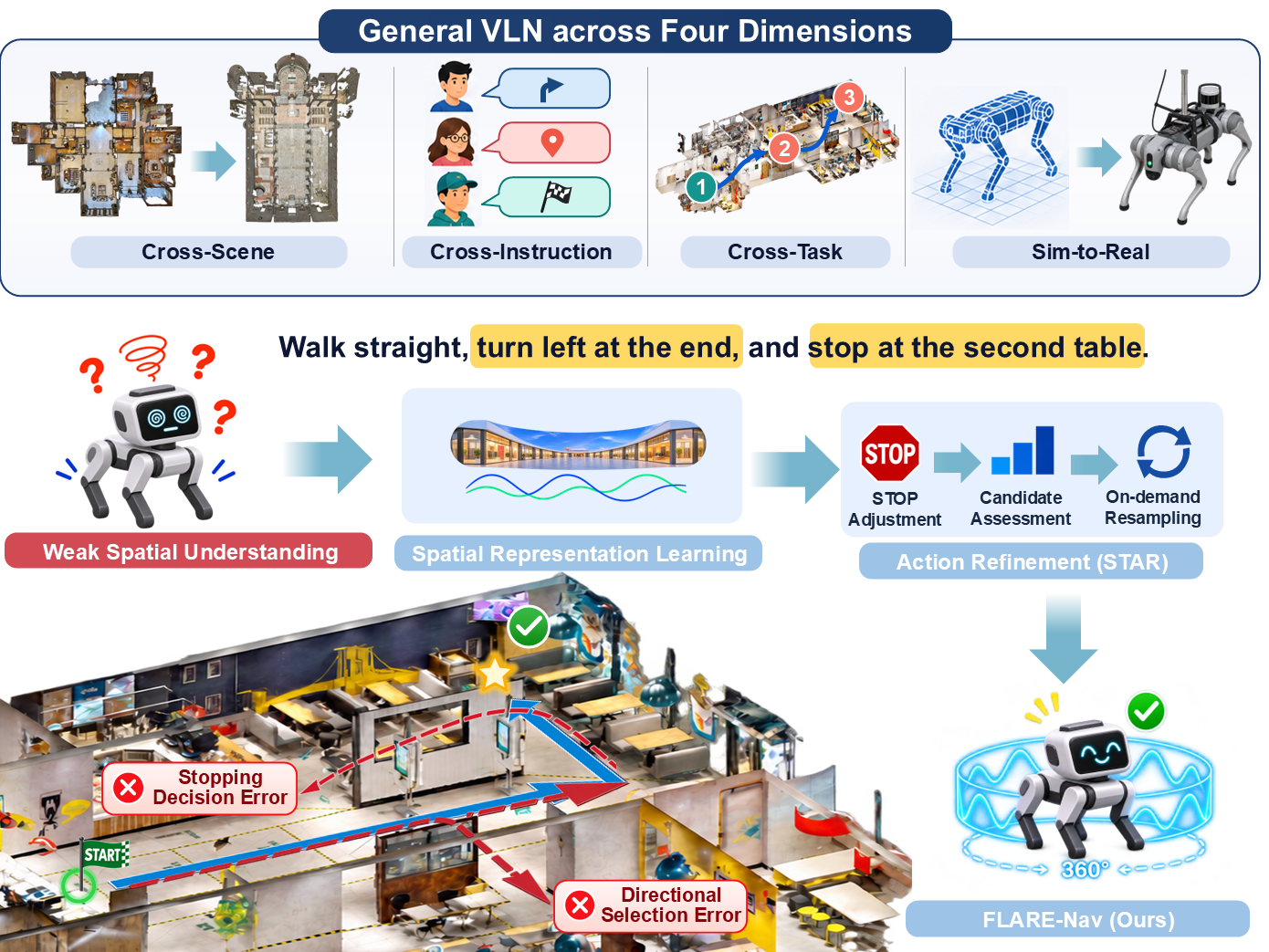}
\caption{\textbf{(Top)} \textbf{General VLN} evaluates generalization across four dimensions: scenes, instruction styles, tasks, and sim-to-real robot deployment. \textbf{(Bottom)} Weak spatial understanding leads to directional selection and stopping decision errors (red dashed arrows). Our \textbf{FLARE-Nav} addresses these failures via \textbf{frequency-guided spatial representation learning} and \textbf{Spatio-Temporal Action Refinement (STAR)} for reliable navigation (blue solid arrows).}
\label{fig:teaser}
\end{figure}

Vision-and-language navigation (VLN) aims to enable agents to navigate previously unseen environments by following natural-language instructions and interpreting visual observations \cite{anderson2018r2r}. 
Despite recent progress, generalization remains a significant challenge for VLN agents.   
While existing studies have primarily focused on generalization to unseen environments within established benchmarks, GSA \cite{hong2025gsa} further considers generalization across diverse scene types and instruction styles. 

These broader requirements make VLN generalization even more demanding.  
To improve generalization, previous methods have explored visual-language pretraining and large-scale data synthesis to broaden training coverage and improve representation transferability \cite{hao2020prevalent,wang2023scalevln}. 
Large language models further enhance instruction understanding and action selection through pretrained knowledge, commonsense reasoning, and navigation chains of thought \cite{zhou2024navgpt,lin2025navcot}. 
More recently, world-model-based methods have explored environmental dynamics and future-state prediction to support action selection and memory retrieval \cite{yao2025navmorph,xu2025memoir}. 


However, predicting future states does not necessarily imply accurate spatial understanding. 
World models may generate visually plausible predictions while failing to preserve underlying geometric relationships \cite{wu2026pdibench}, potentially misleading trajectory planning \cite{chen2026worldmap}. 
In General VLN, limitations in spatial understanding can lead to navigation failures. Fig.~\ref{fig:teaser} illustrates two typical types: \textbf{(1) directional selection errors}, where selected movement candidates deviate from the instructed spatial orientation; and \textbf{(2) stopping decision errors}, where agents fail to stop within the target spatial region indicated by the instruction \cite{lu2026spatialvln,kailing2026bridging,chenghao2025msnav,deng2026spacevln}.
Inspired by recent studies showing that spatial representation learning can enhance spatial understanding and generalization \cite{qu2025spatialvla,ali2025geoaware,zhu2025aether}, we investigate frequency-guided spatial representation learning and spatio-temporal action refinement for improving world-model-based navigation. 

Specifically, we propose \textbf{FLARE-Nav, a \underline{F}requency-Guided \underline{L}earning and \underline{A}ction \underline{RE}finement} method for General VLN. 
First, we introduce an \textbf{angular low-frequency spatial representation} of panoramic observations. Through \textbf{frequency-guided spatial representation learning}, we incorporate this representation into world-model training by supervising both current and future state predictions, promoting spatial understanding that supports navigation generalization. 
Second, we develop \textbf{Spatio-Temporal Action Refinement (STAR)}, which integrates temporal context from navigation history with spatial context from the predicted spatial representation. It refines navigation decisions through stopping adjustment, candidate assessment, and on-demand resampling.

To comprehensively evaluate generalization, we extend the GSA evaluation protocol to four dimensions, including scene generalization, instruction generalization, cross-task transfer, and sim-to-real robot deployment. FLARE-Nav achieves the best overall performance across these dimensions. Furthermore, behavioral analysis shows that FLARE-Nav effectively mitigates both directional selection errors and stopping decision errors, providing further evidence of its improved spatial understanding and navigation decision-making. 
Our contributions are summarized as follows: 


\begin{itemize}
    \item 
    We introduce an angular low-frequency spatial representation of panoramic observations and develop frequency-guided spatial representation learning to incorporate it into world-model training, enhancing spatial understanding for improved navigation generalization. 

    \item 
    We propose STAR, which integrates navigation history with the predicted spatial representation to refine navigation decisions through stopping adjustment, candidate assessment, and on-demand resampling.  

    \item  
    We evaluate FLARE-Nav across four dimensions of General VLN: scene generalization, instruction generalization, cross-task transfer, and sim-to-real robot deployment, achieving the best overall performance across these dimensions.
\end{itemize}

\section{Related Work}

\subsection{Generalization in VLN}

Research on General VLN follows three main directions. \textbf{(1) Data and training strategies} improve representations and broaden training coverage: PREVALENT \cite{hao2020prevalent} pretrains on image-text-action triplets, ScaleVLN \cite{wang2023scalevln} scales synthetic navigation data, and GR-DUET \cite{hong2025gsa} combines persistent topological memory with full-graph pretraining and scene-organized fine-tuning. \textbf{(2) Knowledge and structured reasoning} organize reusable experience and skills: Slow4Fast-VLN \cite{li2026slow4fast} distills navigation records through fast-slow interaction, while SkillNav \cite{ma2026skillnav} uses a vision-language router to compose specialized navigation skills. \textbf{(3) World-model prediction} provides predictive information for navigation: Memoir \cite{xu2025memoir} uses imagined future states to retrieve environmental observations and behavioral histories from persistent memory. 
Building on graph memory and world-model prediction, we introduce an angular low-frequency spatial representation via frequency-guided spatial representation learning, together with spatio-temporal action refinement (STAR), to strengthen navigation generalization across scenes, instruction styles, tasks, and sim-to-real robot deployment.

\subsection{World Models for Navigation}

World models support navigation by predicting environmental states and their transitions along three main directions.
\textbf{(1) Observation Generation.}
Pathdreamer \cite{koh2021pathdreamer} generates future panoramic observations for look-ahead planning, while NWM \cite{bar2025nwm} simulates action-conditioned videos to support trajectory planning and candidate ranking.
\textbf{(2) Unified World-Action Modeling.}
FutureNav \cite{zhang2026futurenav} jointly learns world dynamics and action prediction, while WorldVLN \cite{zhao2026worldvln} predicts short-term world states to guide waypoint generation in aerial VLN.
\textbf{(3) Latent-Space Prediction.}
NavMorph \cite{yao2025navmorph} learns latent dynamics for policy learning, PROSPECT \cite{fan2026prospect} uses future semantic and spatial feature prediction to enrich navigation representations, and Memoir \cite{xu2025memoir} retrieves relevant observations and histories through imagined latent states.
Following latent-space prediction, we supervise both current and multi-step imagined latent states with an angular low-frequency spatial representation, and further couple the resulting predicted spatial representations with on-demand world-model rollouts in STAR to support reliable decision-making.

\subsection{Spatial Representation Learning in World Models}

Spatial representation learning aims to preserve environmental geometry for world-model prediction and navigation. OmniNWM \cite{li2026omninwm} jointly predicts panoramic RGB, semantics, depth, and 3D occupancy, while RAE-NWM \cite{zhang2026raenwm} learns navigation dynamics in dense visual feature space to preserve spatial structure. Related frequency-aware approaches exploit structural properties of visual signals: FreqNav \cite{tang2026freqnav} performs stage-dependent frequency selection, while SHERPA \cite{kang2026sherpa} employs frequency-selective positional encoding for $360^\circ$ panoramic continuity. 

Building on these directions, we introduce an angular low-frequency spatial representation into world-model latent states via frequency-guided spatial representation learning. 
Specifically, angular low-frequency Fourier coefficients of multi-elevation panoramic features form target spatial representations for current and imagined future latent states, while STAR further integrates the predicted spatial representations with temporal navigation context to refine stopping and movement decisions.

\begin{figure*}[t]
\centering
\includegraphics[width=0.8\textwidth]{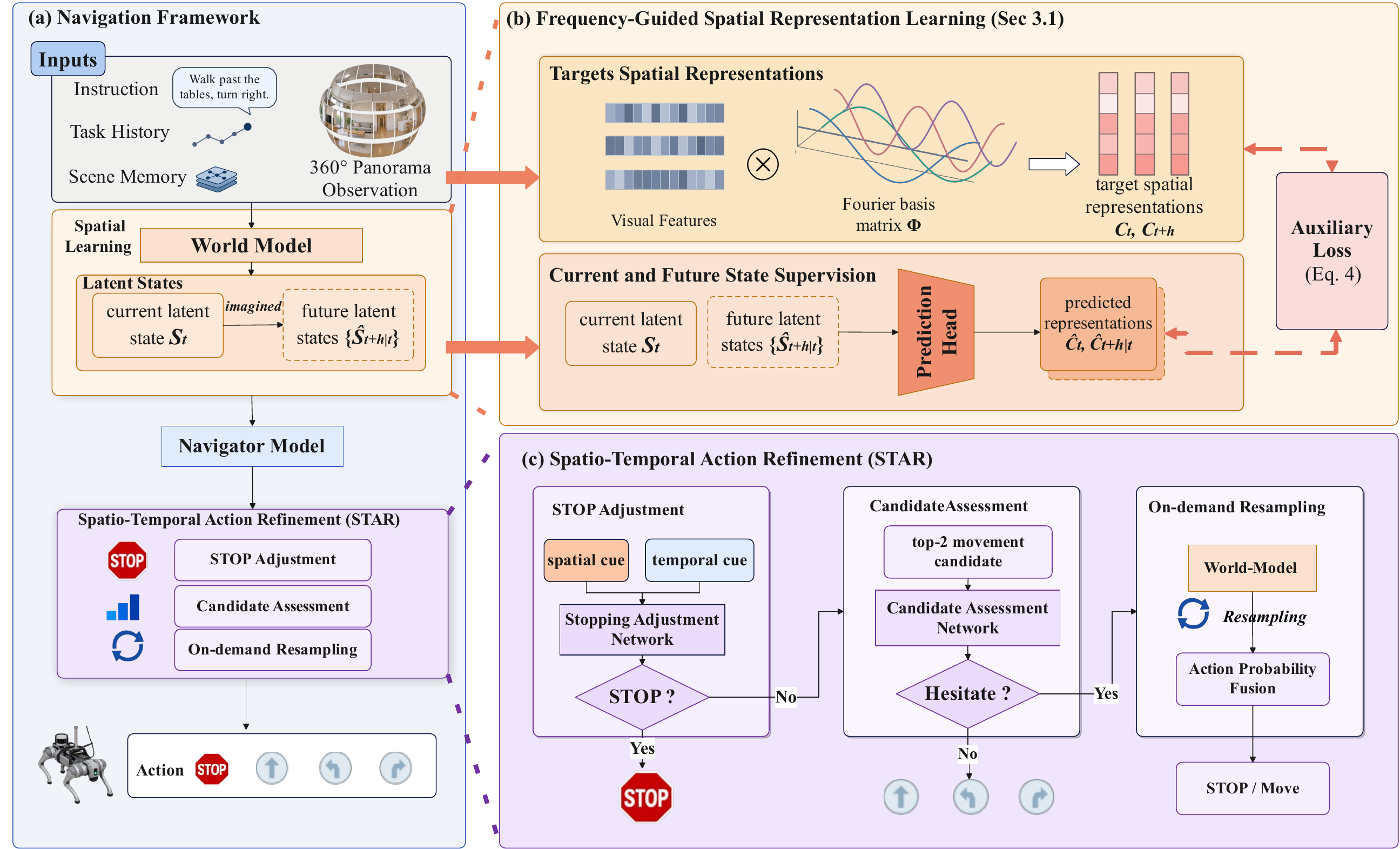} 
\caption{\textbf{Overview of FLARE-Nav.}
\textbf{(a)} A memory-persistent world model supports a three-branch navigator whose action scores are refined by STAR.
\textbf{(b)} Low-frequency angular Fourier coefficients of panoramic features supervise predictions from current and imagined future latent states.
\textbf{(c)} STAR adjusts the STOP score using the current angular prediction (Spatial) and history-conditioned navigation features (Temporal). It assesses the top two moves when their scores are close and resamples from the world model if both reliability scores fall below the threshold.
Flame indicate trainable modules.}
\label{fig:framework}
\end{figure*}

\section{Method}
\label{sec:method}

\textbf{Task formulation.}
In graph memory-based VLN \cite{hong2025gsa}, an agent executes successive navigation tasks within a scene following natural-language instructions $\ell$. 
At step $t$, the instruction $\ell$, a panorama observation $O_t=\{O_{t,v}\}_{v=1}^{n_v}$ consisting of $n_v$ discrete views, the within-task navigation history $\mathcal H_t$, and the persistent cross-task scene memory $\mathcal M_t$ form the current input $\mathcal I_t=(\ell, O_t, \mathcal H_t, \mathcal M_t)$. 
Based on $\mathcal I_t$, the agent selects an action $a_t$ from $\mathcal A_t=\mathcal A_t^{\mathrm{mov}}\cup\{\mathrm{STOP}\}$, where each element in $\mathcal A_t^{\mathrm{mov}}$ corresponds to a navigable node. 
Upon completing the current navigation task, $\mathcal H_t$ is reset while $\mathcal M_t$ retains accumulated observations and trajectories.

\textbf{Framework overview.}
Fig.~\ref{fig:framework} illustrates FLARE-Nav, built upon a memory-persistent world-model backbone \cite{hong2025gsa,xu2025memoir}. At step $t$, the world model encodes $(\ell, O_t, \mathcal H_t)$ into a current latent state $S_t$ and rolls it forward up to $h_{\max}$ future steps to produce imagined future latent states $\{\widehat S_{t+h\mid t}\}_{h=1}^{h_{\max}}$, which query $\mathcal M_t$ for relevant prior experience. 
Next, a three-branch navigator separately combines the instruction $\ell$ with the topological map built from $\mathcal H_t$ (Global branch), current panorama $O_t$ (Local branch), and experience retrieved from $\mathcal M_t$ (Experience branch). For each candidate action $a \in \mathcal A_t$, this produces navigation feature representations $F_{t,a} = \{F_{t,a}^G, F_{t,a}^L, F_{t,a}^E\}$, which are fed into a fusion network to yield candidate action scores $b_{t,a}$. 
The agent then executes the selected action $a_t$ and updates $\mathcal H_t$ and $\mathcal M_t$ accordingly. 

During training, we supervise $S_t$ and $\widehat S_{t+h\mid t}$ with target spatial representations (Sec.~\ref{sec:spatial_representation}). 
At inference, we apply Spatio-Temporal Action Refinement (STAR) to refine $a_t$ using the predicted spatial representation $\widehat C_t$, navigation representations $F_{t,a}$, and scores $b_{t,a}$ (Sec.~\ref{sec:star}).
Finally, Sec.~\ref{sec:training} details the training objectives.

\subsection{Frequency-Guided Spatial Representation Learning}
\label{sec:spatial_representation}

In General VLN, fine-grained object appearances change drastically across scenes, whereas coarse cross-view spatial structures vary smoothly around the $360^\circ$ horizon. 
Since panoramic views form a closed ring, we apply a Fourier transform along the horizontal viewing directions to extract an \textbf{angular low-frequency spatial representation}. 
This representation preserves coarse cross-view spatial structures while filtering out scene-specific appearance variations, thereby promoting navigation generalization.

\textbf{Target spatial representations.} 
We extract visual features from each view of $O_t$ and group them into downward, horizontal, and upward elevation layers: $X_t^{(1)},\, X_t^{(2)},\, X_t^{(3)} \in \mathbb R^{n\times d}$, where $n$ is the number of horizontal views per elevation layer ($n_v = 3n$) and $d$ is the single-view feature dimension. Within each layer, rows are ordered uniformly by azimuth angle $\vartheta_j = 2\pi j/n$ ($j=0,\ldots,n-1$). 
To model smooth feature variations across viewing directions, we define $r = 2k_{\max}+1$ orthonormal real Fourier basis functions up to harmonic order $k_{\max} < n/2$:
\begin{equation*}
\begin{aligned}
\phi_0(\vartheta)&=\frac{1}{\sqrt n},\\
\phi_{2k-1}(\vartheta)&=\sqrt{\frac{2}{n}}\cos(k\vartheta),\\
\phi_{2k}(\vartheta)&=\sqrt{\frac{2}{n}}\sin(k\vartheta),
\qquad k=1,\ldots,k_{\max}.
\end{aligned}
\tag{1}
\end{equation*}
Here, $\phi_0$ captures the overall visual average across all directions. Each cosine and sine pair $(\phi_{2k-1}, \phi_{2k})$ describes broad directional variations across the panorama.

Discretizing these basis functions at the $n$ viewing angles $\{\vartheta_j\}_{j=0}^{n-1}$ forms a fixed Fourier basis matrix $\Phi \in \mathbb R^{r\times n}$ ($\Phi\Phi^\top = I_r$). Multiplying each elevation feature matrix $X_t^{(e)}$ ($e \in \{1,2,3\}$) by $\Phi$ extracts its angular low-frequency Fourier coefficients. Concatenating and normalizing these coefficients across all three elevation layers (Appendix~B.1) yields the target spatial representation $C_t$:
\begin{equation*}
C_t = \bigl[\Phi X_t^{(1)};\, \Phi X_t^{(2)};\, \Phi X_t^{(3)}\bigr] \in \mathbb R^{3r \times d}.
\tag{2}
\end{equation*}
These angular low-frequency Fourier coefficients form a coarse cross-view spatial representation. Meanwhile, the original navigation branches continue to supply fine-grained visual and linguistic details.

\textbf{Current and future state supervision.} 
A shared spatial representation prediction head $g_\psi$ predicts angular low-frequency spatial representations from both the current latent state $S_t$ and imagined future states $\widehat S_{t+h\mid t}$:
\begin{equation*}
\widehat C_t = g_\psi(S_t), \qquad
\widehat C_{t+h\mid t} = g_\psi(\widehat S_{t+h\mid t}),
\tag{3}
\end{equation*}
where $h \in \{1,\ldots,h_{\max}\}$ and $h_{\max}$ is the maximum prediction horizon. During training, $\widehat C_t$ and $\widehat C_{t+h\mid t}$ are supervised by the target spatial representations $C_t$ and $C_{t+h}$ extracted from observations $O_t$ and $O_{t+h}$ along the same trajectory:
\begin{equation*}
\mathcal L_{\mathrm{LF}}
= \alpha \|\widehat C_t - C_t\|_F^2
+ \frac{1-\alpha}{h_{\max}}\sum_{h=1}^{h_{\max}}\|\widehat C_{t+h\mid t} - C_{t+h}\|_F^2,
\tag{4}
\end{equation*}
where $\alpha \in (0,1)$ balances current-state structural retention and multi-step future prediction (Appendix~A). At inference, the predicted spatial representation $\widehat C_t$ provides explicit spatial context for action refinement.

\subsection{Spatio-Temporal Action Refinement (STAR)}
\label{sec:star}

While Sec.~\ref{sec:spatial_representation} instills coarse cross-view spatial representations during training, the base navigator maps holistic features directly to action scores at inference without using the predicted spatial representation $\widehat C_t$ or verifying decision reliability. 
To bridge this gap, \textbf{Spatio-Temporal Action Refinement (STAR)} coordinates spatial and temporal cues across three progressive inference phases (Alg.~\ref{alg:star}). 
Specifically, \emph{spatial information} ($\widehat C_t$, $T_\ell$, $F_{t,a}^L$) captures the predicted spatial representation and local observations, while \emph{temporal information} ($\mathcal H_t$, $\mathcal M_t$, $F_{t,a}^G$, $F_{t,a}^E$, and cross-rollout consistency) captures navigation history and persistent scene memory.

\textbf{Phase 1: Stopping adjustment.}
Judging whether the agent has reached the destination requires aligning the surrounding spatial structure and accumulated navigation progress with the instruction $\ell$. Therefore, whenever movement candidates exist, STAR first calibrates the STOP score before selecting an action. Specifically, the stopping adjustment network $f_{\mathrm{stop}}$ is an attention-based network that cross-attends the predicted spatial representation $\widehat C_t$ (spatial cue), the global history-conditioned STOP feature $F_{t,\mathrm{STOP}}^G$, and a compact score summary (temporal cue) with the instruction tokens $T_\ell$ to predict a scalar adjustment $\delta_{t,\mathrm{stop}}$:
\begin{equation*}
\widetilde b_{t,\mathrm{STOP}} = b_{t,\mathrm{STOP}} + \delta_{t,\mathrm{stop}}.
\tag{5}\label{eq:star_stop}
\end{equation*}
Applying softmax over the updated scores yields the initial action distribution $P_t$ and preliminary choice $a_t = \arg\max_{a \in \mathcal A_t} P_t(a)$. If $a_t = \mathrm{STOP}$ or fewer than two movement candidates exist, STAR directly executes $a_t$.

\textbf{Phase 2: Candidate assessment.}
When multiple movement candidates are available, we examine the score margin $\Delta b_t = b_{t,a_1} - b_{t,a_2}$ between the top two candidates $a_1$ and $a_2$. If $\Delta b_t > \tau$, the leading candidate is decisive and STAR directly executes $a_t = a_1$. Conversely, a small margin ($\Delta b_t \le \tau$) indicates that the policy is hesitating between competing branches. To resolve this hesitation, the self-attention candidate assessment network $f_{\mathrm{move}}$ fuses node-aligned spatio-temporal features $F_{t,a} = \{F_{t,a}^G, F_{t,a}^L, F_{t,a}^E\}$ and scores $b_{t,a}$ across all candidates to estimate reliability scores $\kappa_{t,a} \in (0,1)$:
\begin{equation*}
\widetilde b_{t,a} = b_{t,a} + \log \kappa_{t,a}, \qquad a \in \{a_1, a_2\}.
\tag{6}\label{eq:star_reliability}
\end{equation*}
If $\max(\kappa_{t,a_1}, \kappa_{t,a_2}) \ge \rho$, STAR selects the higher-scoring updated candidate, $a_t = \arg\max_{a \in \{a_1, a_2\}} \widetilde b_{t,a}$.

\textbf{Phase 3: On-demand resampling.}
If both reliability scores fall below $\rho$, neither stopping adjustment nor candidate assessment resolves the hesitation, suggesting that the single rollout may have missed critical context. STAR therefore draws one extra stochastic rollout from the world model using the same pre-decision input $\mathcal I_t$ and applies Phase~1 stopping adjustment to obtain $P'_t$. After aligning $P_t$ and $P'_t$ by candidate identity (padding absent actions with zero probability), STAR selects the action maximizing the averaged distribution:
\begin{equation*}
a_t = \arg\max_{a} \overline P_t(a), \qquad
\overline P_t(a) = \tfrac{1}{2}\bigl(P_t(a) + P'_t(a)\bigr).
\tag{7}\label{eq:star_resample}
\end{equation*}
Appendix~B.2--B.4 provides full architectural and state-commitment details.

\begin{algorithm}[t]
\caption{Spatio-Temporal Action Refinement (STAR) at Step $t$}
\label{alg:star}
\small
\begin{algorithmic}[1]
\Require
\begin{tabular}[t]{@{\hspace{2pt}}l@{\hspace{5pt}}l@{\hspace{10pt}}l@{\hspace{5pt}}l@{}}
$\mathcal I_t$ & Pre-decision input & $\widehat C_t$ & Spatial prediction \\
$F_{t,a}$ & Branch features & $b_{t,a}$ & Initial action scores \\
$\mathcal A_t$ & Valid action set & $\tau, \rho$ & Decision thresholds
\end{tabular}
\Ensure Selected action $a_t$

\Statex \textbf{Phase 1: Stopping Adjustment}
\If{$\mathcal A_t^{\mathrm{mov}} \neq \emptyset$}
    \State \textcolor{RoyalBlue}{$\delta_{t,\mathrm{stop}} \gets f_{\mathrm{stop}}(\widehat C_t, F_{t,\mathrm{STOP}}^G, T_\ell, b_t)$} \Comment{Adjust STOP}
    \State \textcolor{RoyalBlue}{$\widetilde b_{t,\mathrm{STOP}} \gets b_{t,\mathrm{STOP}} + \delta_{t,\mathrm{stop}}$} \Comment{Eq.~\eqref{eq:star_stop}}
\EndIf
\State $P_t \gets \operatorname{softmax}(\widetilde b_{t,\mathrm{STOP}}, \{b_{t,a}\}_{a \in \mathcal A_t^{\mathrm{mov}}})$
\State $a_t \gets \arg\max_{a \in \mathcal A_t} P_t(a)$
\If{$a_t = \mathrm{STOP}$ \textbf{or} $|\mathcal A_t^{\mathrm{mov}}| < 2$}
    \State \Return $a_t$
\EndIf

\Statex \textbf{Phase 2: Candidate Assessment}
\State $(a_1, a_2) \gets \Call{TopTwo}{b_t, \mathcal A_t^{\mathrm{mov}}}$
\If{$b_{t,a_1} - b_{t,a_2} > \tau$}
    \State $a_t \gets a_1$
    \State \Return $a_t$ \Comment{Clear winner}
\EndIf
\State \textcolor{RoyalBlue}{$(\kappa_{t,a_1}, \kappa_{t,a_2}) \gets f_{\mathrm{move}}\bigl(\{F_{t,a}, b_{t,a}\}_{a \in \mathcal A_t^{\mathrm{mov}}}\bigr)$} \Comment{Assess top-2}
\If{$\max(\kappa_{t,a_1}, \kappa_{t,a_2}) \geq \rho$}
    \State \textcolor{RoyalBlue}{$\widetilde b_{t,a_i} \gets b_{t,a_i} + \log \kappa_{t,a_i}$}, $i \in \{1,2\}$ \Comment{Eq.~\eqref{eq:star_reliability}}
    \State $a_t \gets \arg\max_{a \in \{a_1, a_2\}} \widetilde b_{t,a}$
    \State \Return $a_t$
\EndIf

\Statex \textbf{Phase 3: On-Demand Resampling}
\State \textcolor{RoyalBlue}{$(\widehat C'_t, \mathcal A'_t, b'_t) \gets \Call{WorldModelRollout}{\mathcal I_t}$} \Comment{Resample}
\State Compute $P'_t$ via Phase~1 (Lines 1--5)
\State \textcolor{RoyalBlue}{$\overline P_t(a) \gets \tfrac{1}{2}\bigl(P_t(a) + P'_t(a)\bigr)$}, $a \in \mathcal A_t \cup \mathcal A'_t$ \Comment{Eq.~\eqref{eq:star_resample}}
\State $a_t \gets \arg\max_{a} \overline P_t(a)$
\State \Return $a_t$
\end{algorithmic}
\end{algorithm}

\subsection{Optimization Objective}
\label{sec:training}

\textbf{Stage 1: Navigation and frequency-guided spatial representation learning.}
We jointly optimize the navigation, world-model, and spatial representation objectives:
\begin{equation*}
\mathcal L_{\mathrm{learn}}
=
\underbrace{\mathcal L_{\mathrm{nav}}+\mathcal L_{\mathrm{WM}}}_{\mathcal L_{\mathrm{base}}}
+\lambda\mathcal L_{\mathrm{LF}}.
\tag{8}\label{eq:training_objective}
\end{equation*}
Here, the navigation loss $\mathcal L_{\mathrm{nav}}$ supervises action selection through imitation learning.
The world-model loss $\mathcal L_{\mathrm{WM}}$ retains the backbone's state-observation contrastive, reward-prediction, latent KL, and multi-step prediction terms with their original weights. 
The spatial representation objective $\mathcal L_{\mathrm{LF}}$ supervises predicted spatial representations from current and imagined future states.
During training, we freeze the observation encoder and update only the remaining backbone parameters and the spatial representation prediction head $g_\psi$. 

\textbf{Stage 2: STAR training.}
We freeze the Stage-1 model and train only STAR's stopping adjustment network $f_{\mathrm{stop}}$ and candidate assessment network $f_{\mathrm{move}}$.
The STOP target $P_t^\star(\mathrm{STOP})$ is set to $1$ if the geodesic distance to the goal is below $3\,\mathrm{m}$, and $0$ otherwise. 
For each of the two highest-scoring movement candidates $a_i$ ($i \in \{1,2\}$), the target $\kappa_{t,a_i}^\star$ is set to $1$ if the shortest-path teacher accepts that move, and $0$ otherwise.
The per-step training objectives are defined as:
\begin{equation*}
\begin{aligned}
\mathcal L_{\mathrm{stop}}
&= \operatorname{BCE}\bigl(P_t(\mathrm{STOP}),\, P_t^\star(\mathrm{STOP})\bigr),\\
\mathcal L_{\mathrm{move}}
&= \tfrac{1}{2}\sum_{i=1}^{2}
   \operatorname{BCE}\bigl(\kappa_{t,a_i},\, \kappa_{t,a_i}^\star\bigr)
\end{aligned}
\tag{9}\label{eq:star_loss}
\end{equation*}

\vspace{-4pt}
\section{Experiments}
\vspace{-4pt}
\label{sec:experiments}

\begin{table*}[!t]
\centering
\caption{Comparison on GSA-R2R. R-User averages five styles. Local results report mean $\pm$ SD over three runs. Bold denotes the best mean. Memoir* is retrained and selected under matched settings (full baseline methods are in Appendix~C).}
\label{tab:gsa_main}
\vspace{-3pt}
\fontsize{8}{8.8}\selectfont
\setlength{\tabcolsep}{1.6pt}\renewcommand{\arraystretch}{1.02}
\resizebox{0.98\textwidth}{!}{%
\begin{tabular}{@{}lcccccccccccc@{}}
\toprule
Method & \multicolumn{3}{c}{R-Basic} & \multicolumn{3}{c}{R-User} & \multicolumn{3}{c}{N-Basic} & \multicolumn{3}{c}{N-Scene} \\
\cmidrule(lr){2-4}\cmidrule(lr){5-7}\cmidrule(lr){8-10}\cmidrule(lr){11-13}
 & SR$\uparrow$ & SPL$\uparrow$ & nDTW$\uparrow$ & SR$\uparrow$ & SPL$\uparrow$ & nDTW$\uparrow$ & SR$\uparrow$ & SPL$\uparrow$ & nDTW$\uparrow$ & SR$\uparrow$ & SPL$\uparrow$ & nDTW$\uparrow$ \\
\midrule
\multicolumn{13}{l}{\cellcolor{black!7}\emph{Data and training-driven methods (including memory baselines)}} \\
HAMT \cite{chen2021hamt} / BEVBert \cite{an2023bevbert} & 48 / 58 & 44 / 45 & -- & 46 / 55 & 42 / 43 & -- & 42 / 46 & 38 / 35 & -- & 34 / 39 & 30 / 27 & -- \\
DUET \cite{chen2022duet} & 57.7 & 47.0 & 55.6 & 54.58 & 44.90 & -- & 48.1 & 37.3 & 45.9 & 39.6 & 30.1 & 40.9 \\
DUET + BT \cite{wang2020active} & 61.3\textsuperscript{\fontsize{5.5}{6}\selectfont$\pm$0.6} & 57.7\textsuperscript{\fontsize{5.5}{6}\selectfont$\pm$0.3} & 70.1\textsuperscript{\fontsize{5.5}{6}\selectfont$\pm$0.5} & 59.04 & 55.66 & -- & 49.5\textsuperscript{\fontsize{5.5}{6}\selectfont$\pm$0.8} & 46.0\textsuperscript{\fontsize{5.5}{6}\selectfont$\pm$0.8} & 59.4\textsuperscript{\fontsize{5.5}{6}\selectfont$\pm$0.9} & 41.2\textsuperscript{\fontsize{5.5}{6}\selectfont$\pm$1.5} & 38.2\textsuperscript{\fontsize{5.5}{6}\selectfont$\pm$1.2} & 51.3\textsuperscript{\fontsize{5.5}{6}\selectfont$\pm$1.2} \\
TourHAMT \cite{krantz2023ir2r} & 14.9\textsuperscript{\fontsize{5.5}{6}\selectfont$\pm$0.1} & 12.2\textsuperscript{\fontsize{5.5}{6}\selectfont$\pm$0.1} & 34.7\textsuperscript{\fontsize{5.5}{6}\selectfont$\pm$0.1} & 14.66 & 11.98 & -- & 11.0\textsuperscript{\fontsize{5.5}{6}\selectfont$\pm$0.2} & 8.6\textsuperscript{\fontsize{5.5}{6}\selectfont$\pm$0.2} & 32.2\textsuperscript{\fontsize{5.5}{6}\selectfont$\pm$0.1} & 9.7\textsuperscript{\fontsize{5.5}{6}\selectfont$\pm$0.1} & 8.0\textsuperscript{\fontsize{5.5}{6}\selectfont$\pm$0.1} & 32.3\textsuperscript{\fontsize{5.5}{6}\selectfont$\pm$0.1} \\
OVER-NAV & 22.3\textsuperscript{\fontsize{5.5}{6}\selectfont$\pm$0.3} & 16.8\textsuperscript{\fontsize{5.5}{6}\selectfont$\pm$0.2} & 37.1\textsuperscript{\fontsize{5.5}{6}\selectfont$\pm$0.1} & 20.40 & 16.06 & -- & 16.6\textsuperscript{\fontsize{5.5}{6}\selectfont$\pm$0.2} & 13.0\textsuperscript{\fontsize{5.5}{6}\selectfont$\pm$0.1} & 35.0\textsuperscript{\fontsize{5.5}{6}\selectfont$\pm$0.2} & 16.7\textsuperscript{\fontsize{5.5}{6}\selectfont$\pm$0.4} & 12.6\textsuperscript{\fontsize{5.5}{6}\selectfont$\pm$0.2} & 34.6\textsuperscript{\fontsize{5.5}{6}\selectfont$\pm$0.3} \\
GR-DUET \cite{hong2025gsa} & 69.3\textsuperscript{\fontsize{5.5}{6}\selectfont$\pm$0.2} & 64.3\textsuperscript{\fontsize{5.5}{6}\selectfont$\pm$0.1} & 71.4\textsuperscript{\fontsize{5.5}{6}\selectfont$\pm$0.1} & 64.76 & 59.80 & -- & 56.6\textsuperscript{\fontsize{5.5}{6}\selectfont$\pm$0.1} & 51.5\textsuperscript{\fontsize{5.5}{6}\selectfont$\pm$0.1} & 61.0\textsuperscript{\fontsize{5.5}{6}\selectfont$\pm$0.1} & 48.1\textsuperscript{\fontsize{5.5}{6}\selectfont$\pm$0.1} & 42.8\textsuperscript{\fontsize{5.5}{6}\selectfont$\pm$0.1} & 53.7\textsuperscript{\fontsize{5.5}{6}\selectfont$\pm$0.1} \\
\multicolumn{13}{l}{\cellcolor{black!7}\emph{Large-model reasoning and skill composition}} \\
NavGPT-2 \cite{zhou2024navgpt2} & 58 & 45 & -- & 56 & 45 & -- & 48 & 35 & -- & -- & -- & -- \\
Slow4Fast-VLN \cite{li2026slow4fast} & \textbf{70.8}\textsuperscript{\fontsize{5.5}{6}\selectfont$\pm$0.1} & 65.0\textsuperscript{\fontsize{5.5}{6}\selectfont$\pm$0.1} & 72.1\textsuperscript{\fontsize{5.5}{6}\selectfont$\pm$0.1} & 66.04 & 60.30 & -- & 58.4\textsuperscript{\fontsize{5.5}{6}\selectfont$\pm$0.2} & 52.9\textsuperscript{\fontsize{5.5}{6}\selectfont$\pm$0.1} & 62.4\textsuperscript{\fontsize{5.5}{6}\selectfont$\pm$0.3} & 50.7\textsuperscript{\fontsize{5.5}{6}\selectfont$\pm$0.1} & 46.6\textsuperscript{\fontsize{5.5}{6}\selectfont$\pm$0.1} & 57.8\textsuperscript{\fontsize{5.5}{6}\selectfont$\pm$0.3} \\
\multicolumn{13}{l}{\cellcolor{black!7}\emph{World models}} \\
Memoir \cite{xu2025memoir} & 69.8\textsuperscript{\fontsize{5.5}{6}\selectfont$\pm$0.2} & 64.9\textsuperscript{\fontsize{5.5}{6}\selectfont$\pm$0.4} & 73.3\textsuperscript{\fontsize{5.5}{6}\selectfont$\pm$0.2} & \textbf{66.10} & 61.28 & -- & 57.7\textsuperscript{\fontsize{5.5}{6}\selectfont$\pm$0.1} & 52.0\textsuperscript{\fontsize{5.5}{6}\selectfont$\pm$0.1} & 61.9\textsuperscript{\fontsize{5.5}{6}\selectfont$\pm$0.4} & 50.2\textsuperscript{\fontsize{5.5}{6}\selectfont$\pm$0.3} & 44.8\textsuperscript{\fontsize{5.5}{6}\selectfont$\pm$0.4} & 56.2\textsuperscript{\fontsize{5.5}{6}\selectfont$\pm$0.6} \\
Memoir* \cite{xu2025memoir} & 69.36\textsuperscript{\fontsize{5.5}{6}\selectfont$\pm$0.21} & 65.42\textsuperscript{\fontsize{5.5}{6}\selectfont$\pm$0.23} & 73.93\textsuperscript{\fontsize{5.5}{6}\selectfont$\pm$0.22} & 65.39\textsuperscript{\fontsize{5.5}{6}\selectfont$\pm$0.03} & 61.64\textsuperscript{\fontsize{5.5}{6}\selectfont$\pm$0.04} & 71.09\textsuperscript{\fontsize{5.5}{6}\selectfont$\pm$0.01} & 58.59\textsuperscript{\fontsize{5.5}{6}\selectfont$\pm$0.19} & 53.81\textsuperscript{\fontsize{5.5}{6}\selectfont$\pm$0.17} & 63.60\textsuperscript{\fontsize{5.5}{6}\selectfont$\pm$0.11} & 50.22\textsuperscript{\fontsize{5.5}{6}\selectfont$\pm$0.12} & 46.43\textsuperscript{\fontsize{5.5}{6}\selectfont$\pm$0.18} & 58.21\textsuperscript{\fontsize{5.5}{6}\selectfont$\pm$0.13} \\
\rowcolor{blue!5}
FLARE-Nav & 70.24\textsuperscript{\fontsize{5.5}{6}\selectfont$\pm$0.15} & \textbf{67.25}\textsuperscript{\fontsize{5.5}{6}\selectfont$\pm$0.19} & \textbf{75.49}\textsuperscript{\fontsize{5.5}{6}\selectfont$\pm$0.19} & 66.09\textsuperscript{\fontsize{5.5}{6}\selectfont$\pm$0.10} & \textbf{62.57}\textsuperscript{\fontsize{5.5}{6}\selectfont$\pm$0.09} & \textbf{71.94}\textsuperscript{\fontsize{5.5}{6}\selectfont$\pm$0.04} & \textbf{59.42}\textsuperscript{\fontsize{5.5}{6}\selectfont$\pm$0.14} & \textbf{56.18}\textsuperscript{\fontsize{5.5}{6}\selectfont$\pm$0.12} & \textbf{66.14}\textsuperscript{\fontsize{5.5}{6}\selectfont$\pm$0.05} & \textbf{51.10}\textsuperscript{\fontsize{5.5}{6}\selectfont$\pm$0.07} & \textbf{47.53}\textsuperscript{\fontsize{5.5}{6}\selectfont$\pm$0.11} & \textbf{59.18}\textsuperscript{\fontsize{5.5}{6}\selectfont$\pm$0.05} \\
\bottomrule
\end{tabular}
}
\vspace{-4pt}
\end{table*}

\begin{table*}[!t]
\caption{Navigation performance across five User instruction styles in OOD non-residential scenes (mean $\pm$ SD over three runs).}
\label{tab:user_ood}
\vspace{-3pt}
\centering
\fontsize{8}{9.0}\selectfont
\setlength{\tabcolsep}{3.5pt}
\renewcommand{\arraystretch}{1.0}
\newcommand{\rsd}[1]{\textsuperscript{$\pm$#1}}
\begin{tabular}{@{}l*{10}{c}@{}}
\toprule
Method & \multicolumn{2}{c}{Child} & \multicolumn{2}{c}{Keith} & \multicolumn{2}{c}{Moira} & \multicolumn{2}{c}{Rachel} & \multicolumn{2}{c}{Sheldon} \\
\cmidrule(lr){2-3}\cmidrule(lr){4-5}\cmidrule(lr){6-7}\cmidrule(lr){8-9}\cmidrule(lr){10-11}
 & SR$\uparrow$ & SPL$\uparrow$ & SR$\uparrow$ & SPL$\uparrow$ & SR$\uparrow$ & SPL$\uparrow$ & SR$\uparrow$ & SPL$\uparrow$ & SR$\uparrow$ & SPL$\uparrow$ \\
\midrule
GR-DUET \cite{hong2025gsa} & 51.31\rsd{0.41} & 46.11\rsd{0.41} & 52.69\rsd{0.32} & 47.74\rsd{0.22} & 49.02\rsd{0.08} & 44.17\rsd{0.12} & 52.57\rsd{0.28} & 47.61\rsd{0.19} & 49.50\rsd{0.23} & 44.35\rsd{0.32} \\
Memoir \cite{xu2025memoir} & 53.23\rsd{0.10} & 47.99\rsd{0.08} & 54.98\rsd{0.57} & 50.44\rsd{0.47} & 50.97\rsd{0.06} & 46.04\rsd{0.18} & 54.40\rsd{0.49} & 49.72\rsd{0.45} & 51.78\rsd{0.16} & 46.72\rsd{0.08} \\
\rowcolor{blue!5}
FLARE-Nav & \textbf{54.31}\rsd{0.46} & \textbf{50.83}\rsd{0.47} & \textbf{56.19}\rsd{0.29} & \textbf{53.19}\rsd{0.31} & \textbf{52.54}\rsd{0.26} & \textbf{49.04}\rsd{0.26} & \textbf{56.56}\rsd{0.53} & \textbf{53.39}\rsd{0.50} & \textbf{53.09}\rsd{0.17} & \textbf{49.71}\rsd{0.22} \\
\bottomrule
\end{tabular}
\vspace{-6pt}
\end{table*}

\subsection{Experimental Setup}

\textbf{Datasets and metrics.}
We evaluate FLARE-Nav across four dimensions: scene types, instruction styles, tasks, and sim-to-real robot deployment. 
GSA-R2R \cite{hong2025gsa} comprises 150 held-out scenes, including 75 in-distribution (ID) residential (R) scenes and 75 out-of-distribution (OOD) non-residential (N) scenes, paired with Basic, Scene, and five User instruction styles. 
IR2R \cite{krantz2023ir2r} and IR2R-CE organize tasks into multi-instruction tours in discrete and continuous environments to test persistent navigation and cross-task transfer. 
For sim-to-real robot deployment, we evaluate the agent on a physical quadruped robot in indoor and outdoor OOD environments.
Metrics include SR, SPL, nDTW, OSR, NE, TL, SDTW, and tour-level nDTW(t-nDTW)\cite{krantz2023ir2r}.

\textbf{Implementation details.}
Following Sec.~\ref{sec:training}, we initialize from pretrained Memoir weights and optimize Stage~1 ($\mathcal{L}_{\mathrm{learn}}$, Eq.~\eqref{eq:training_objective}) with harmonic order $k_{\max}=2$ ($r=5$) and horizon $h_{\max}=3$. 
In Stage~2, we freeze the backbone and train STAR's stopping adjustment network $f_{\mathrm{stop}}$ and candidate assessment network $f_{\mathrm{move}}$ via $\mathcal{L}_{\mathrm{stop}}$ and $\mathcal{L}_{\mathrm{move}}$ (Eq.~\eqref{eq:star_loss}), setting $\tau$ to the median training movement gap and $\rho=0.75$.
\emph{Memoir} denotes official published/released results, whereas \emph{Memoir*} is our matched baseline retrained and selected under identical settings. 
Local results report mean $\pm$ SD over three runs (Appendix~B.10).

\subsection{Generalization Results}
\label{sec:generalization_results}

\textbf{Cross-scene generalization.}
Table~\ref{tab:gsa_main} reports results on ID residential and OOD non-residential splits.
When transferring to commercial and public buildings (N-Basic) with scene-specific descriptions (N-Scene), fine-grained appearances change drastically, whereas coarse cross-view spatial structures remain smooth.
FLARE-Nav, which learns and leverages such coarse-grained spatial representations, achieves the highest SR, SPL, and nDTW on both OOD splits, outperforming Memoir by \textbf{4.18} and \textbf{2.73} percentage points in SPL on N-Basic and N-Scene, respectively.
These consistent improvements demonstrate the effectiveness of our design in cross-scene generalization.

\textbf{Cross-instruction generalization.}
As shown in Table~\ref{tab:gsa_main}, FLARE-Nav achieves the highest mean SPL of \textbf{62.57\%} on R-User.
In OOD scenes, it consistently outperforms Memoir across all five User instruction styles, with SPL improvements of \textbf{2.75--3.67} percentage points (Table~\ref{tab:user_ood}).
These consistent gains demonstrate the effectiveness of our design in generalizing across diverse instruction styles, even in unseen environments.

\begin{table}[!t]
\caption{IR2R Val Unseen results (\%) for in-domain training and frozen transfer from GSA (three runs; full baselines in Appendix~E).}
\label{tab:ir2r_unseen}
\vspace{-4pt}
\centering
\fontsize{8}{9.0}\selectfont
\setlength{\tabcolsep}{1.0pt}
\renewcommand{\arraystretch}{1.0}
\newcommand{\rsd}[1]{\textsuperscript{$\pm$#1}}
\begingroup
\setbox0=\hbox\bgroup
\begin{tabular}{@{}lcccc@{}}
\toprule
Method & SR$\uparrow$ & SPL$\uparrow$ & nDTW$\uparrow$ & t-nDTW$\uparrow$ \\
\midrule
\multicolumn{5}{l}{\cellcolor{black!7}\emph{IR2R in-domain}} \\
HAMT \cite{chen2021hamt} / OVER-NAV \cite{zhao2024overnav} & 56 / 60 & 54 / 57 & 66 / 69 & 50 / 55 \\
TourHAMT \cite{krantz2023ir2r} & 39\rsd{1} & 36\rsd{0} & 52\rsd{0} & 32\rsd{1} \\
DUET \cite{chen2022duet} / GR-DUET \cite{hong2025gsa} & 69.2 / 72.7 & 58.0 / 67.9 & 65.0 / 74.5 & 47.0 / 54.8 \\
Memoir \cite{xu2025memoir} & 77.6\rsd{0.5} & 73.3\rsd{0.1} & 79.2\rsd{0.2} & 66.9\rsd{0.7} \\
Memoir* \cite{xu2025memoir} & 77.55\rsd{0.21} & 73.80\rsd{0.17} & 79.97\rsd{0.12} & 67.17\rsd{0.26} \\
\rowcolor{blue!5}
FLARE-Nav & \textbf{77.91}\rsd{0.33} & \textbf{74.24}\rsd{0.35} & \textbf{80.95}\rsd{0.27} & \textbf{69.40}\rsd{0.50} \\
\midrule
\multicolumn{5}{l}{\cellcolor{black!7}\emph{GSA $\rightarrow$ IR2R (frozen transfer)}} \\
Memoir \cite{xu2025memoir} & 76.43\rsd{0.29} & 72.55\rsd{0.29} & 79.29\rsd{0.27} & 65.42\rsd{0.59} \\
Memoir* \cite{xu2025memoir} & 77.56\rsd{0.11} & 74.39\rsd{0.15} & 80.69\rsd{0.06} & 69.20\rsd{0.41} \\
\rowcolor{blue!5}
FLARE-Nav & \textbf{78.12}\rsd{0.32} & \textbf{75.42}\rsd{0.26} & \textbf{81.59}\rsd{0.09} & \textbf{71.64}\rsd{0.14} \\
\bottomrule
\end{tabular}
\egroup
\ifdim\wd0>\columnwidth
  \resizebox{\columnwidth}{!}{\box0}%
\else
  \box0
\fi
\endgroup
\vspace{-4pt}
\end{table}

\begin{table}[!t]
\caption{Continuous navigation on IR2R-CE under frozen discrete-to-continuous transfer (full Seen/Unseen table in Appendix~J.1).}
\label{tab:ir2r_ce}
\vspace{-4pt}
\centering
\fontsize{8}{9.0}\selectfont
\setlength{\tabcolsep}{2.6pt}
\renewcommand{\arraystretch}{1.0}
\begin{tabular}{@{}lccccc@{}}
\toprule
Method & SR$\uparrow$ & SPL$\uparrow$ & nDTW$\uparrow$ & TL (m)$\downarrow$ & NE (m)$\downarrow$ \\
\midrule
Memoir* \cite{xu2025memoir} (Val Seen) & 45.11 & 32.71 & 52.24 & 21.96 & 4.97 \\
\rowcolor{blue!5}
FLARE-Nav (Val Seen) & \textbf{47.93} & \textbf{36.50} & \textbf{56.33} & \textbf{20.34} & \textbf{4.88} \\
\midrule
Memoir* \cite{xu2025memoir} (Val Unseen) & 44.41 & 32.00 & 50.05 & 23.67 & 5.12 \\
\rowcolor{blue!5}
FLARE-Nav (Val Unseen) & \textbf{47.42} & \textbf{36.97} & \textbf{57.60} & \textbf{15.00} & \textbf{4.83} \\
\bottomrule
\end{tabular}
\vspace{-15pt}
\end{table}

\textbf{Cross-task generalization.}
Unlike single-instruction navigation in GSA-R2R, IR2R requires completing multi-instruction tours, while IR2R-CE further extends navigation to continuous environments.
Without task-specific fine-tuning, FLARE-Nav achieves \textbf{75.42\%} SPL and \textbf{71.64\%} t-nDTW on IR2R Val Unseen (Table~\ref{tab:ir2r_unseen}), outperforming Memoir* by \textbf{1.03} and \textbf{2.44} percentage points, respectively.
On IR2R-CE Val Unseen, it further improves SPL by \textbf{4.97} and nDTW by \textbf{7.55} percentage points over Memoir* (Table~\ref{tab:ir2r_ce}).
These consistent improvements demonstrate the effectiveness of our design in generalizing across different navigation tasks and environments.

\begin{table}[!t]
\caption{Sim-to-real robot deployment performance across 30 OOD navigation tasks in indoor and outdoor environments on a quadruped robot.}
\label{tab:robot_ood}
\vspace{-4pt}
\centering
\fontsize{8}{9.0}\selectfont
\setlength{\tabcolsep}{3.5pt}
\renewcommand{\arraystretch}{1.0}
\begin{tabular}{@{}lccccc@{}}
\toprule
Method & TL (m)$\downarrow$ & NE (m)$\downarrow$ & OSR (\%)$\uparrow$ & SR (\%)$\uparrow$ & SPL (\%)$\uparrow$ \\
\midrule
GR-DUET \cite{hong2025gsa} & 15.01 & 4.60 & 46.7 & 43.3 & 35.9 \\
Memoir* \cite{xu2025memoir} & 13.56 & 3.74 & 50.0 & 46.7 & 40.3 \\
\rowcolor{blue!5}
FLARE-Nav & \textbf{12.38} & \textbf{3.13} & \textbf{70.0} & \textbf{63.3} & \textbf{56.5} \\
\bottomrule
\end{tabular}
\vspace{-6pt}
\end{table}

\textbf{Sim-to-real robot deployment.}
We evaluate GR-DUET, Memoir, and FLARE-Nav on a physical quadruped robot across 30 indoor and outdoor OOD navigation tasks involving diverse instruction styles (Table~\ref{tab:robot_ood}).
Despite real-world sensor noise and actuation uncertainties, FLARE-Nav achieves the best performance across all metrics.
Compared with Memoir*, it improves SR by \textbf{16.6} and SPL by \textbf{16.2} percentage points, while reducing navigation error (NE) from 3.74\,m to \textbf{3.13\,m}.
These improvements demonstrate the effectiveness of our design in transferring navigation capabilities from simulation to real-world.

\subsection{Ablation Studies}
\label{sec:ablations}

\begin{table*}[!t]
\caption{Ablations of FLARE-Nav on GSA-R2R. \emph{w/o STAR} uses our default angular Fourier target ($k_{\max}=2, r=5$) and serves as the reference backbone for the target and action-refinement comparisons.}
\label{tab:flare_ablation}
\centering
\fontsize{8}{9.0}\selectfont
\setlength{\tabcolsep}{3.2pt}
\renewcommand{\arraystretch}{1.0}
\newcommand{\rsd}[1]{\textsuperscript{$\pm$#1}}
\resizebox{0.98\textwidth}{!}{%
\begin{tabular}{@{}l*{9}{c}@{}}
\toprule
Method & \multicolumn{3}{c}{R-Basic} & \multicolumn{3}{c}{N-Basic} & \multicolumn{3}{c}{N-Scene} \\
\cmidrule(lr){2-4}\cmidrule(lr){5-7}\cmidrule(lr){8-10}
 & SR$\uparrow$ & SPL$\uparrow$ & nDTW$\uparrow$ & SR$\uparrow$ & SPL$\uparrow$ & nDTW$\uparrow$ & SR$\uparrow$ & SPL$\uparrow$ & nDTW$\uparrow$ \\
\midrule
\multicolumn{10}{l}{\cellcolor{black!7}\emph{Component ablation}} \\
\rowcolor{blue!5}
FLARE-Nav & \textbf{70.24}\rsd{0.15} & \textbf{67.25}\rsd{0.19} & \textbf{75.49}\rsd{0.19} & \textbf{59.42}\rsd{0.14} & \textbf{56.18}\rsd{0.12} & \textbf{66.14}\rsd{0.05} & \textbf{51.10}\rsd{0.07} & \textbf{47.53}\rsd{0.11} & \textbf{59.18}\rsd{0.05} \\
w/o STAR & 69.92\rsd{0.21} & 66.35\rsd{0.25} & 74.76\rsd{0.17} & 59.07\rsd{0.17} & 55.13\rsd{0.21} & 65.06\rsd{0.08} & 50.86\rsd{0.23} & 47.00\rsd{0.28} & 58.57\rsd{0.15} \\
w/o STAR and Spatial rep. & 69.36\rsd{0.21} & 65.42\rsd{0.23} & 73.93\rsd{0.22} & 58.59\rsd{0.19} & 53.81\rsd{0.17} & 63.60\rsd{0.11} & 50.22\rsd{0.12} & 46.43\rsd{0.18} & 58.21\rsd{0.13} \\
\multicolumn{10}{l}{\cellcolor{black!7}\emph{Alternative prediction targets (w/o STAR)}} \\
Omnidirectional mean (DC-only, $k_{\max}=0$) & 69.63\rsd{0.11} & 64.76\rsd{0.15} & 73.06\rsd{0.10} & 58.60\rsd{0.13} & 52.97\rsd{0.08} & 62.38\rsd{0.04} & 51.00\rsd{0.12} & 45.59\rsd{0.19} & 56.55\rsd{0.10} \\
Random orthonormal projection & 69.38\rsd{0.05} & 65.37\rsd{0.01} & 74.04\rsd{0.05} & 58.09\rsd{0.13} & 53.30\rsd{0.11} & 63.55\rsd{0.06} & 50.47\rsd{0.17} & 46.64\rsd{0.24} & 58.42\rsd{0.09} \\
Discrete cosine basis (DCT) & 69.01\rsd{0.08} & 64.35\rsd{0.08} & 72.74\rsd{0.02} & 57.43\rsd{0.41} & 52.53\rsd{0.35} & 62.85\rsd{0.17} & 49.03\rsd{0.15} & 43.13\rsd{0.05} & 54.17\rsd{0.08} \\
\multicolumn{10}{l}{\cellcolor{black!7}\emph{Alternative action refinement strategies (w/o STAR)}} \\
+ Entropy-gated resampling \cite{scalena2026eager} & 69.93\rsd{0.12} & 66.39\rsd{0.17} & 74.80\rsd{0.19} & 58.85\rsd{0.07} & 54.96\rsd{0.06} & 65.10\rsd{0.12} & 51.07\rsd{0.22} & 47.12\rsd{0.16} & 58.60\rsd{0.16} \\
+ Anti-backtracking \cite{chen2022duet} & 70.02\rsd{0.17} & 66.50\rsd{0.22} & 74.84\rsd{0.17} & 59.06\rsd{0.10} & 55.17\rsd{0.11} & 65.14\rsd{0.07} & 50.92\rsd{0.18} & 47.10\rsd{0.09} & 58.51\rsd{0.11} \\
\bottomrule
\end{tabular}
}
\end{table*}

\textbf{Component analysis.}
Table~\ref{tab:flare_ablation} evaluates the contributions of spatial representation learning and STAR.
Adding spatial representation learning improves N-Basic SPL from 53.81\% to 55.13\% (+1.32 points), while incorporating STAR further increases it to \textbf{56.18\%} (+1.05 points).
Consistent improvements across all three splits demonstrate the complementary contributions of both components.

\textbf{Prediction targets}
On the \emph{w/o STAR} backbone, we compare our angular Fourier target ($k_{\max}=2$) with dimension-matched DCT and random orthonormal projections, as well as a DC-only target ($k_{\max}=0$; Table~\ref{tab:flare_ablation}).
The Fourier basis naturally captures the cyclic directional structure of $360^\circ$ panoramas, and achieves improvements of \textbf{2.60} and \textbf{1.83} SPL points over DCT and random projections on N-Basic, respectively.
These results support the effectiveness of angular Fourier target for learning  coarse cross-view spatial structure.
Additional ablations on the future supervision horizon are provided in Appendix~F.10.

\begin{figure}[!t]
\centering
\includegraphics[width=0.89\columnwidth]{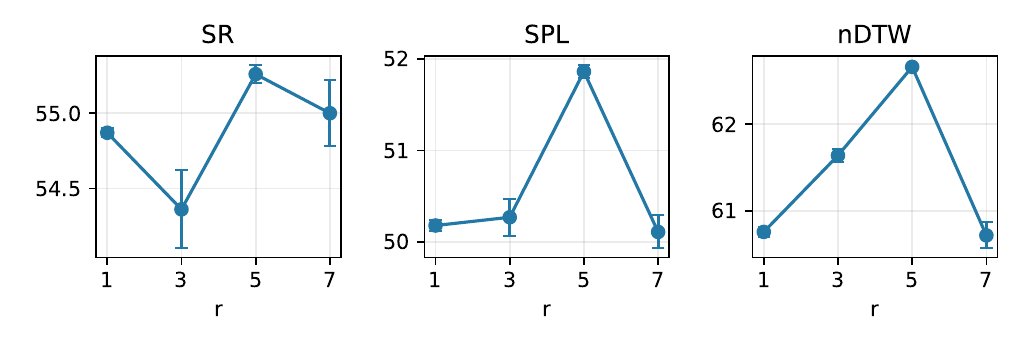}
\vspace{-6pt}
\caption{\textbf{Impact of maximum harmonic order $k_{\max}$ ($r=2k_{\max}+1$) on OOD performance}, averaged over N-Basic and N-Scene (mean $\pm$ SD, three runs).}
\label{fig:angular_bandwidth}
\vspace{-14pt}
\end{figure}

\textbf{Harmonic order $k_{\max}$ and STAR strategies.}
Fig.~\ref{fig:angular_bandwidth} varies the maximum harmonic order $k_{\max} \in \{0,1,2,3\}$ ($r=2k_{\max}+1$) in Eq.~(1). 
Retaining only the DC average ($k_{\max}=0, r=1$) discards directional geometry, whereas higher harmonics ($k_{\max}=3, r=7$) admit scene-specific appearance noise that hurts OOD transfer. 
Setting $k_{\max}=2$ ($r=5$) best captures coarse cross-view spatial representations, yielding the highest OOD SR, SPL, and nDTW. 

Moreover, on the same \emph{w/o STAR} backbone (Table~\ref{tab:flare_ablation}), STAR outperforms both trigger-matched entropy-gated resampling \cite{scalena2026eager} and heuristic anti-backtracking \cite{chen2022duet}, suggesting that assessing action reliability provides more effective guidance than distributional uncertainty or revisit avoidance alone.
\vspace{-5pt}
\subsection{Behavioral Analysis and Inference Cost}
\label{sec:behavior_and_cost}

\begin{table*}[!t]
\caption{\textbf{Directional and stopping behavior on GSA-R2R.}
Differences are FLARE-Nav minus Memoir*, with 95\% confidence intervals in brackets.
(a) SDTW gains by instruction group.
(b) Changes in remaining travel distance, goal-region exit rate, and final failure rate after both models first approach within $3\,\mathrm{m}$ of the goal.}
\label{tab:behavior_combined}
\centering
\scriptsize
\setlength{\tabcolsep}{1.0pt}
\renewcommand{\arraystretch}{1.0}
\begin{subtable}[t]{0.49\textwidth}
\centering
\caption{SDTW gains on direction-related tasks}
\begin{tabular*}{\linewidth}{@{\extracolsep{\fill}}lcccc@{}}
\toprule
Task group & ID Tasks & ID $\Delta$SDTW & OOD Tasks & OOD $\Delta$SDTW \\
\midrule
Turn / Orient. & 4,242 & \textbf{+1.19} [+0.35, +2.00] & 5,901 & \textbf{+1.27} [+0.61, +1.94] \\
Dir.\ Stopping & 5,944 & \textbf{+1.28} [+0.67, +1.83] & 5,993 & \textbf{+1.26} [+0.39, +2.19] \\
Sequential Dir. & 5,975 & \textbf{+1.92} [+1.22, +2.56] & 8,117 & \textbf{+1.78} [+0.88, +2.73] \\
No Explicit Dir. & 490 & +0.34 [-1.67, +2.43] & 594 & +0.28 [-1.64, +2.12] \\
Random-600 Ref. & 600 & \textbf{+2.04} [+0.31, +3.85] & 600 & \textbf{+2.44} [+0.83, +4.10] \\
\bottomrule
\end{tabular*}
\end{subtable}%
\hfill
\begin{subtable}[t]{0.49\textwidth}
\centering
\caption{Behavior after approaching the goal ($<3\,\mathrm{m}$)}
\renewcommand{\arraystretch}{1.12}
\begin{tabular*}{\linewidth}{@{\extracolsep{\fill}}lccc@{}}
\toprule
Split & Rem.\ Len.\ (m) & Exit Rate (pp) & Fail Rate (pp) \\
\midrule
R-Basic & \textbf{-0.32} [-0.41, -0.26] & \textbf{-1.89} [-2.39, -1.45] & \textbf{-1.39} [-1.84, -0.97] \\
N-Basic & \textbf{-0.68} [-1.01, -0.41] & \textbf{-4.45} [-6.82, -2.51] & \textbf{-2.84} [-4.16, -1.64] \\
N-Scene & \textbf{-0.17} [-0.28, -0.06] & \textbf{-1.42} [-2.44, -0.47] & \textbf{-0.89} [-1.75, -0.08] \\
\bottomrule
\end{tabular*}
\end{subtable}
\end{table*}

\begin{figure*}[!t]
\centering
\vspace{8pt}
\includegraphics[width=0.245\textwidth]{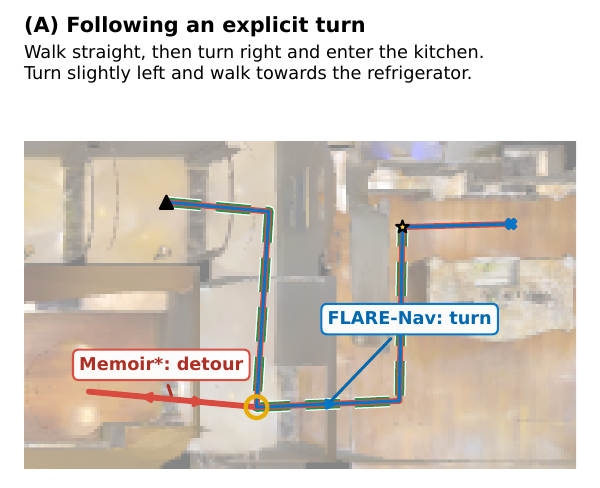}\hfill
\includegraphics[width=0.245\textwidth]{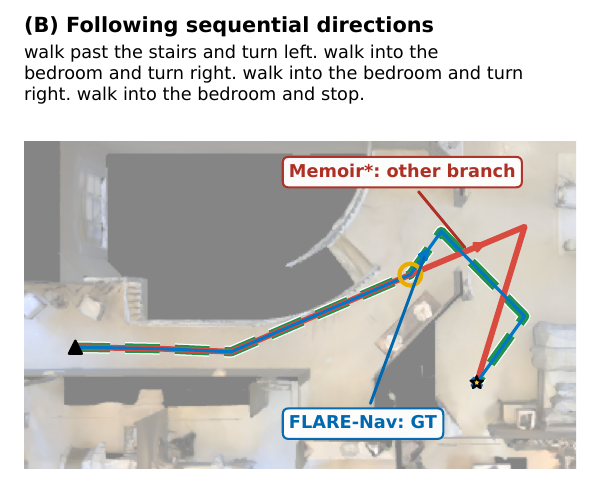}\hfill
\includegraphics[width=0.245\textwidth]{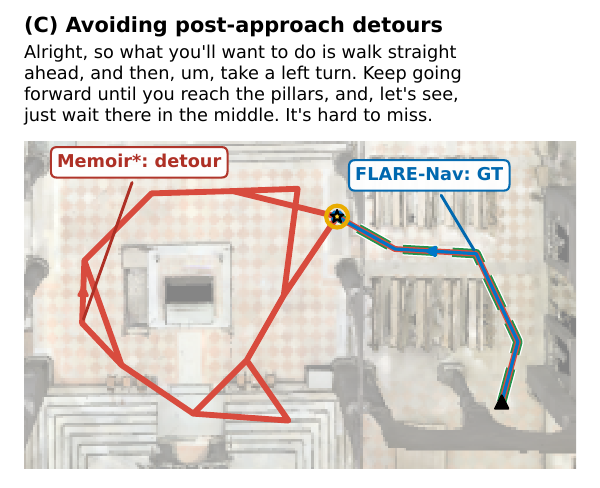}\hfill
\includegraphics[width=0.245\textwidth]{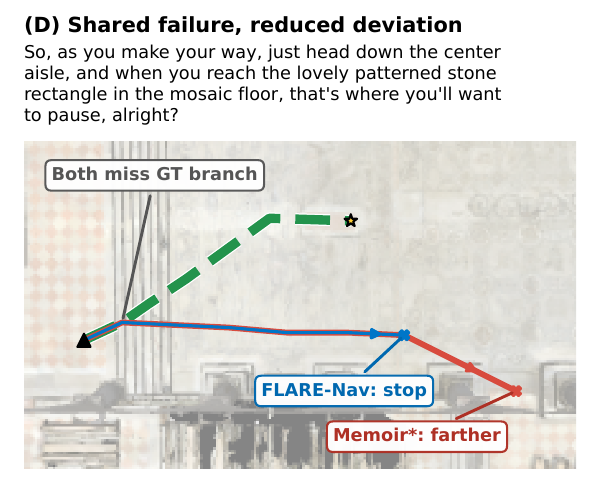}
\vspace{4pt}
\caption{\textbf{Qualitative navigation comparisons on GSA-R2R.} FLARE-Nav follows directional constraints more closely in (A) turning and (B) successive direction changes, and reduces (C) detours after approaching the goal and (D) wandering in a failure case. Dashed green, red, and blue paths denote the reference trajectory, Memoir*, and FLARE-Nav, respectively; triangles, stars, and crosses mark starts, goals, and endpoints.}
\label{fig:trajectory_cases}
\end{figure*}

\textbf{Mitigating directional and stopping failures.}
We conduct paired comparisons between FLARE-Nav and Memoir* across 32,400 GSA-R2R test tasks (Table~\ref{tab:behavior_combined}).
We categorize instructions into Turn / Orient. (turning, orientation, straight-ahead, and stair commands, excluding the following two categories), Dir. Stopping (direction-constrained stopping), and Sequential Dir. (ordered directional constraints), where the latter two may overlap.
No Explicit Dir. and Random-600 Ref. serve as reference groups, containing instructions without explicit directional constraints and 600 randomly sampled tasks per domain, respectively.

For \textbf{directional selection}, FLARE-Nav improves SDTW across all three directional groups in both ID and OOD scenes, with all six 95\% confidence intervals above zero.
The largest numerical gains occur on Sequential Dir. (+1.92 ID and +1.78 OOD points), indicating more faithful navigation under successive directional constraints.
These improvements are consistent with spatial understanding, where learned angular representations and history-informed action refinement help align movement decisions with instructed directions.

For \textbf{stopping decisions}, we compare paired runs where both models approach within $3\,\mathrm{m}$ of the goal, measuring subsequent travel distance, goal-region exit rate, and final failure rate.
FLARE-Nav reduces all three measures across every split, with reductions of $0.68\,\mathrm{m}$, $4.45$, and $2.84$ percentage points on N-Basic, respectively.
These results suggest that leveraging spatial context for stopping decisions helps the agent better recognize its proximity to the target and avoid unnecessary movement. 

Moreover, Fig.~\ref{fig:trajectory_cases} provides qualitative examples of improved directional selection and stopping decision. 

\begin{table}[!t]
\caption{Inference cost on four scenes (2,400 tasks, batch size 4). $^{\dagger}$Slow4Fast-VLN memory is a weight-storage estimate (11B BF16).}
\label{tab:inference_cost}
\vspace{-2pt}
\centering
\fontsize{8}{9.0}\selectfont
\setlength{\tabcolsep}{3pt}
\renewcommand{\arraystretch}{1.0}
\begin{tabular}{@{}lcccc@{}}
\toprule
Model & SR$\uparrow$ & SPL$\uparrow$ & GFLOPs/task$\downarrow$ & GPU mem.\ (MiB)$\downarrow$ \\
\midrule
Slow4Fast-VLN$^{\dagger}$ \cite{li2026slow4fast} & -- & -- & -- & $\approx$20,981$^{\dagger}$ \\
GR-DUET \cite{hong2025gsa} & 67.92 & 61.97 & 190.60 & 9974 \\
Memoir \cite{xu2025memoir} & \emph{68.54} & 63.07 & \emph{137.32} & \emph{3418} \\
w/o STAR & 68.46 & \emph{64.32} & \textbf{120.33} & \textbf{3090} \\
\rowcolor{blue!5}
FLARE-Nav & \textbf{69.04} & \textbf{65.56} & 178.81 & 3606 \\
\bottomrule
\end{tabular}
\vspace{-8pt}
\end{table}

\textbf{Inference efficiency.}
In Table~\ref{tab:inference_cost} (2,400 tasks across four scenes), \emph{w/o STAR} improves SPL by 1.25 points over Memoir while lowering compute (120.33 vs.\ 137.32 GFLOPs/task) and peak memory (3090 vs.\ 3418\,MiB) due to shorter paths. 
With STAR enabled, the thresholds $(\tau, \rho)$ trigger on-demand resampling in only 37.32\%--47.65\% of valid steps on GSA Test (Appendix~H), requiring 178.81 GFLOPs/task and 3606\,MiB of GPU memory. 
This footprint remains lighter than GR-DUET (190.60 GFLOPs/task, 9974\,MiB) and orders of magnitude smaller than the LLM-based Slow4Fast-VLN ($\approx$21\,GB).

\vspace{-4pt}
\section{Conclusion}
\vspace{-5pt}
In this paper, we present \textbf{FLARE-Nav} for General VLN. We introduce an \textbf{angular low-frequency spatial representation} of panoramic observations and incorporate it into world-model training via \textbf{frequency-guided spatial representation learning} over current and multi-step imagined states, preserving coarse cross-view spatial representations while filtering out scene-specific appearance noise. At inference, \textbf{STAR} integrates predicted spatial representations with navigation history and persistent scene memory to refine navigation decisions via stopping adjustment, candidate assessment, and on-demand resampling. Extensive experiments demonstrate generalization across scenes, instruction styles, tasks, and sim-to-real robot deployment.


{\small\bibliographystyle{ieeenat_fullname}\bibliography{main}}

@inproceedings{anderson2018r2r,
  author = {Peter Anderson and Qi Wu and Damien Teney and Jake Bruce and Mark Johnson and Niko S{\"u}nderhauf and Ian Reid and Stephen Gould and Anton van den Hengel},
  title = {Vision-and-Language Navigation: Interpreting Visually-Grounded Navigation Instructions in Real Environments},
  booktitle = {Proceedings of the IEEE/CVF Conference on Computer Vision and Pattern Recognition (CVPR)},
  year = {2018}, pages = {3674--3683}
}

@inproceedings{chen2021hamt,
  author = {Shizhe Chen and Pierre-Louis Guhur and Cordelia Schmid and Ivan Laptev},
  title = {History Aware Multimodal Transformer for Vision-and-Language Navigation},
  booktitle = {Conference on Neural Information Processing Systems (NeurIPS)},
  volume = {34}, pages = {5834--5847}, year = {2021}
}

@inproceedings{chen2022duet,
  author = {Shizhe Chen and Pierre-Louis Guhur and Makarand Tapaswi and Cordelia Schmid and Ivan Laptev},
  title = {Think Global, Act Local: Dual-Scale Graph Transformer for Vision-and-Language Navigation},
  booktitle = {Proceedings of the IEEE/CVF Conference on Computer Vision and Pattern Recognition (CVPR)},
  pages = {16537--16547}, year = {2022}
}

@inproceedings{krantz2023ir2r,
  author = {Jacob Krantz and Shurjo Banerjee and Wang Zhu and Jason Corso and Peter Anderson and Stefan Lee and Jesse Thomason},
  title = {Iterative Vision-and-Language Navigation},
  booktitle = {Proceedings of the IEEE/CVF Conference on Computer Vision and Pattern Recognition (CVPR)},
  pages = {14921--14930}, year = {2023}
}

@inproceedings{hong2025gsa,
  author = {Haodong Hong and Yanyuan Qiao and Sen Wang and Jiajun Liu and Qi Wu},
  title = {General Scene Adaptation for Vision-and-Language Navigation},
  booktitle = {International Conference on Learning Representations (ICLR)},
  year = {2025}
}

@article{xu2025memoir,
  author = {Yunzhe Xu and Yiyuan Pan and Zhe Liu},
  title = {Dream to Recall: Imagination-Guided Experience Retrieval for Memory-Persistent Vision-and-Language Navigation},
  journal = {IEEE Transactions on Pattern Analysis and Machine Intelligence},
  volume = {48}, number = {8}, pages = {9035--9049}, year = {2026}
}

@inproceedings{ma2026skillnav,
  author = {Tianyi Ma and Yue Zhang and Zehao Wang and Parisa Kordjamshidi},
  title = {Breaking Down and Building Up: Mixture of Skill-Based Vision-and-Language Navigation Agents},
  booktitle = {Proceedings of the Annual Meeting of the Association for Computational Linguistics (Volume 1: Long Papers)},
  pages = {13035--13065}, year = {2026}
}

@inproceedings{li2026slow4fast,
  author = {Yang Li and Aming Wu and Zihao Zhang and Yahong Han},
  title = {Towards Open Environments and Instructions: General Vision-Language Navigation via Fast-Slow Interactive Reasoning},
  booktitle = {Proceedings of the IEEE/CVF Conference on Computer Vision and Pattern Recognition (CVPR)},
  year = {2026},
  pages = {25184--25192}
}

@inproceedings{wang2023scalevln,
  author = {Zun Wang and Jialu Li and Yicong Hong and Yi Wang and Qi Wu and Mohit Bansal and Stephen Gould and Hao Tan and Yu Qiao},
  title = {Scaling Data Generation in Vision-and-Language Navigation},
  booktitle = {Proceedings of the IEEE/CVF International Conference on Computer Vision (ICCV)},
  year = {2023},
  pages = {12009--12020}
}

@inproceedings{bar2025nwm,
  author = {Amir Bar and Gaoyue Zhou and Danny Tran and Trevor Darrell and Yann LeCun},
  title = {Navigation World Models},
  booktitle = {Proceedings of the IEEE/CVF Conference on Computer Vision and Pattern Recognition (CVPR)},
  year = {2025}, pages = {15791--15801}
}

@article{fan2026prospect,
  author = {Zehua Fan and Wenqi Lyu and Wenxuan Song and Linge Zhao and Yifei Yang and Xi Wang and Junjie He and Lida Huang and Haiyan Liu and Bingchuan Sun and Guangjun Bao and Xuanyao Mao and Liang Xu and Yan Wang and Feng Gao},
  title = {{PROSPECT}: Unified Streaming Vision-Language Navigation via Semantic--Spatial Fusion and Latent Predictive Representation},
  journal = {IEEE Robotics and Automation Letters},
  volume = {11}, number = {11}, pages = {13071--13078},
  year = {2026}
}

@misc{tang2026freqnav,
  author = {Yin Tang and Jiawei Ma and Jiahao Li and Hao Zhang and Zhemin Sun and Jianqiao Sun and Deyu Zhang},
  title = {{FreqNav}: Stage-Wise Frequency Routing for Object-Oriented Aerial Vision-Language Navigation},
  howpublished = {arXiv preprint arXiv:2608.00970v1},
  eprint = {2608.00970v1},
  archivePrefix = {arXiv},
  year = {2026}
}

@inproceedings{yao2025navmorph,
  author = {Xuan Yao and Junyu Gao and Changsheng Xu},
  title = {{NavMorph}: A Self-Evolving World Model for Vision-and-Language Navigation in Continuous Environments},
  booktitle = {Proceedings of the IEEE/CVF International Conference on Computer Vision (ICCV)},
  year = {2025}, pages = {5536--5546}
}

@inproceedings{hao2020prevalent,
  author = {Weituo Hao and Chunyuan Li and Xiujun Li and Lawrence Carin and Jianfeng Gao},
  title = {Towards Learning a Generic Agent for Vision-and-Language Navigation via Pre-Training},
  booktitle = {Proceedings of the IEEE/CVF Conference on Computer Vision and Pattern Recognition (CVPR)},
  year = {2020}, 
  pages = {13137--13146}
}

@inproceedings{zhou2024navgpt,
  author = {Gengze Zhou and Yicong Hong and Qi Wu},
  title = {{NavGPT}: Explicit Reasoning in Vision-and-Language Navigation with Large Language Models},
  booktitle = {Proceedings of the AAAI Conference on Artificial Intelligence},
  year = {2024}, 
  volume = {38},
  number = {7},
  pages = {7641--7649}
}

@article{lin2025navcot,
  author = {Bingqian Lin and Yunshuang Nie and Ziming Wei and Jiaqi Chen and Shikui Ma and Jianhua Han and Hang Xu and Xiaojun Chang and Xiaodan Liang},
  title = {{NavCoT}: Boosting {LLM}-Based Vision-and-Language Navigation via Learning Disentangled Reasoning},
  journal = {IEEE Transactions on Pattern Analysis and Machine Intelligence},
  year = {2025},
  volume = {47},
  number = {7},
  pages = {5945--5957}
}

@misc{wu2026pdibench,
  author = {Jiaxin Wu and Yihao Pi and Yinling Zhang and Yuheng Li and Xueyan Zou},
  title = {Quantitative Video World Model Evaluation for Geometric-Consistency},
  howpublished = {arXiv preprint arXiv:2605.15185},
  eprint = {2605.15185},
  archivePrefix = {arXiv}, year = {2026}
}

@misc{chen2026worldmap,
  author = {Hongjin Chen and Shangyun Jiang and Tonghua Su and Chen Gao and Xinlei Chen and Yong Li and Zhibo Chen},
  title = {{WorldMAP}: Bootstrapping Vision-Language Navigation Trajectory Prediction with Generative World Models},
  howpublished = {arXiv preprint arXiv:2604.07957},
  eprint = {2604.07957},
  archivePrefix = {arXiv}, year = {2026}
}

@inproceedings{zhu2025aether,
  author = {Haoyi Zhu and Yifan Wang and Jianjun Zhou and Wenzheng Chang and Yang Zhou and Zizun Li and Junyi Chen and Chunhua Shen and Jiangmiao Pang and Tong He},
  title = {Aether: Geometric-Aware Unified World Modeling},
  booktitle = {Proceedings of the IEEE/CVF International Conference on Computer Vision (ICCV)},
  year = {2025}, 
  pages = {8535--8546}
}

@inproceedings{koh2021pathdreamer,
  author = {Jing Yu Koh and Honglak Lee and Yinfei Yang and Jason Baldridge and Peter Anderson},
  title = {{PathDreamer}: A World Model for Indoor Navigation},
  booktitle = {Proceedings of the IEEE/CVF International Conference on Computer Vision (ICCV)},
  year = {2021}, 
  pages = {14738--14748}
}

@misc{zhang2026futurenav,
  author = {Lingfeng Zhang and Zeying Gong and Xiaoshuai Hao and Haoxiang Fu and Qiang Zhang and Mingliang Zhou and Hangjun Ye and Xiaojun Liang and Junwei Liang and Wenbo Ding},
  title = {{FutureNav}: Unified World-Action Modeling for Vision-and-Language Navigation},
  howpublished = {arXiv preprint arXiv:2606.30367},
  eprint = {2606.30367},
  archivePrefix = {arXiv}, year = {2026}
}

@misc{zhao2026worldvln,
  author = {Baining Zhao and Jiacheng Xu and Weicheng Feng and Xin Zhang and Zhaolu Wang and Haoyang Wang and Shilong Ji and Ziyou Wang and Jianjie Fang and Zhiheng Zheng and Weichen Zhang and Yu Shang and Wei Wu and Chen Gao and Xinlei Chen and Yong Li},
  title = {{WorldVLN}: Autoregressive World Action Model for Aerial Vision-Language Navigation},
  howpublished = {arXiv preprint arXiv:2605.15964},
  eprint = {2605.15964},
  archivePrefix = {arXiv}, year = {2026}
}

@misc{zhang2026raenwm,
  author = {Mingkun Zhang and Wangtian Shen and Fan Zhang and Haijian Qin and Zihao Pei and Ziyang Meng},
  title = {{RAE-NWM}: Navigation World Model in Dense Visual Representation Space},
  howpublished = {arXiv preprint arXiv:2603.09241},
  eprint = {2603.09241},
  archivePrefix = {arXiv}, year = {2026}
}

@inproceedings{qu2025spatialvla,
  title={{SpatialVLA}: Exploring Spatial Representations for Visual-Language-Action Models},
  author={Qu, Delin and Song, Haoming and Chen, Qizhi and Yao, Yuanqi and Ye, Xinyi and Gu, Jiayuan and Wang, Zhigang and Ding, Yan and Zhao, Bin and Wang, Dong and Li, Xuelong},
  booktitle={Proceedings of Robotics: Science and Systems (RSS)},
  year={2025}
}

@misc{ali2025geoaware,
  title={{GeoAware-VLA}: Implicit Geometry Aware Vision-Language-Action Model},
  author={Abouzeid, Ali and Mansour, Malak and Sun, Zezhou and Song, Dezhen},
  howpublished = {arXiv preprint arXiv:2509.14117v1},
  eprint = {2509.14117v1},
  archivePrefix = {arXiv},
  year={2025}
}

@inproceedings{li2026omninwm,
  title     = {{OmniNWM}: Omniscient Driving Navigation World Models},
  author    = {Li, Bohan and Ma, Zhuang and Du, Dalong and Peng, Baorui and Liang, Zhujin and Liu, Zhenqiang and Guo, Xianda and Zhu, Zheng and Ma, Chao and Jin, Yueming and Jin, Xin and Zhao, Hao and Zeng, Wenjun},
  booktitle = {European Conference on Computer Vision (ECCV)},
  pages     = {187--208},
  year      = {2026}
}

@misc{kang2026sherpa,
  title      = {{SHERPA}: Seam-aware Harmonized {ERP} Adaptation for Open-Domain {$360^\circ$} Panorama Generation},
  author     = {Kang, Jungwoon and Kim, Jaehun and Yu, Yiwon and Jang, Hyungyum and Lee, Sanghoon and Kim, Jongyoo},
  year       = {2026},
  howpublished = {arXiv preprint arXiv:2606.12213},
  eprint = {2606.12213},
  archivePrefix = {arXiv}
}

@inproceedings{scalena2026eager,
  title     = {{EAG}er: Entropy-Aware {GE}ne{R}ation for Adaptive Inference-Time Scaling},
  author    = {Scalena, Daniel and Zotos, Leonidas and Fersini, Elisabetta
               and Nissim, Malvina and {\"U}st{\"u}n, Ahmet},
  booktitle = {Proceedings of the 43rd International Conference on Machine Learning (ICML)},
  series    = {Proceedings of Machine Learning Research},
  volume    = {306},
  pages     = {108078--108092},
  year      = {2026}
}

@misc{lu2026spatialvln,
  author = {Lu Yue and Yue Fan and Shiwei Lian and Yu Zhao and Jiaxin Yu and Liang Xie and Feitian Zhang},
  title = {{Spatial-VLN}: Zero-Shot Vision-and-Language Navigation With Explicit Spatial Perception and Exploration},
  howpublished = {arXiv preprint arXiv:2601.12766},
  eprint = {2601.12766},
  archivePrefix = {arXiv},
  year = {2026}
}

@inproceedings{kailing2026bridging,
  author = {Li, Kailing and Qian, Tianwen and Yang, Lijin and Fu, Yuqian and Gong, Jingyu and Wang, Xiaoling and He, Liang},
  title = {Bridging the {2D-3D} Gap: A Hierarchical Semantic-Geometric Map for Vision Language Navigation},
  booktitle = {Proceedings of the IEEE/CVF Conference on Computer Vision and Pattern Recognition (CVPR)},
  year = {2026},
  month = {June},
  pages = {15243--15252}
}

@inproceedings{chenghao2025msnav,
  author = {Liu, Chenghao and Zhou, Zhimu and Zhang, Jiachen and Zhang, Minghao and Huang, Songfang and Duan, Huiling},
  title = {{MSNav}: Zero-Shot Vision-and-Language Navigation with Dynamic Memory and {LLM} Spatial Reasoning},
  booktitle = {IEEE International Conference on Acoustics, Speech and Signal Processing (ICASSP)},
  year = {2026},
  pages = {20112--20116}
}

@misc{deng2026spacevln,
  author = {Yucheng Deng and Pingrui Lai and Xinhai Li and Chenjia Bai and Xiaoheng Deng and Chengnuo Sun and Xuelong Li and Hua Yang},
  title = {{SpaceVLN}: A Zero-Shot Vision-and-Language Navigation Agent with Online Spatial Cognitive Memory and Reasoning},
  howpublished = {arXiv preprint arXiv:2606.08992},
  eprint = {2606.08992},
  archivePrefix = {arXiv},
  year = {2026}
}

@inproceedings{an2023bevbert,
  author = {Dong An and Yuankai Qi and Yangguang Li and Yan Huang and Liang Wang and Tieniu Tan and Jing Shao},
  title = {{BEVBert}: Multimodal Map Pre-training for Language-guided Navigation},
  booktitle = {Proceedings of the IEEE/CVF International Conference on Computer Vision (ICCV)},
  year = {2023},
  pages = {2737--2748}
}

@inproceedings{wang2020active,
  author = {Hanqing Wang and Wenguan Wang and Tianmin Shu and Wei Liang and Jianbing Shen},
  title = {Active Visual Information Gathering for Vision-Language Navigation},
  booktitle = {European Conference on Computer Vision (ECCV)},
  year = {2020},
  pages = {307--322}
}

@inproceedings{zhao2024overnav,
  author = {Ganlong Zhao and Guanbin Li and Weikai Chen and Yizhou Yu},
  title = {{OVER-NAV}: Elevating Iterative Vision-and-Language Navigation with Open-Vocabulary Detection and StructurEd Representation},
  booktitle = {Proceedings of the IEEE/CVF Conference on Computer Vision and Pattern Recognition (CVPR)},
  year = {2024},
  pages = {16296--16306}
}

@inproceedings{zhou2024navgpt2,
  author = {Gengze Zhou and Yicong Hong and Zun Wang and Xin Eric Wang and Qi Wu},
  title = {{NavGPT-2}: Unleashing Navigational Reasoning Capability for Large Vision-Language Models},
  booktitle = {European Conference on Computer Vision (ECCV)},
  year = {2024},
  pages = {260--278}
}

\end{document}